\pdfoutput=1
\documentclass{article}

\PassOptionsToPackage{numbers, compress}{natbib}

\usepackage[main, final]{neurips_2026}

\usepackage[utf8]{inputenc}
\usepackage[T1]{fontenc}
\PassOptionsToPackage{dvipsnames,table}{xcolor}
\usepackage{hyperref}
\usepackage{url}
\usepackage{booktabs}
\usepackage{amsmath}
\usepackage{amsfonts}
\usepackage{nicefrac}
\usepackage{microtype}
\usepackage{xcolor}

\usepackage{enumitem}
\usepackage{amssymb}
\usepackage{bm}
\usepackage{wrapfig}
\usepackage{subcaption}
\usepackage{graphicx}
\usepackage{multirow}
\usepackage{makecell}

\newcommand{\method}{\textsc{PACE}}

\definecolor{progWarmHL}{RGB}{255, 240, 220}
\definecolor{progWarmRule}{RGB}{196, 118, 54}
\title{
    $\vcenter{\hbox{\begin{tabular}{@{}c@{}}
        PACE: Progress Actively-internalized Conditioning \\
        Execution for Long-horizon Manipulation
    \end{tabular}}}$
}

\author{%
  Fei Ni, Zhuo Chen, Xianze Yao, Zerui Chen, Changrui Chen, \\
  \bfseries Yifu Yuan, Shan Luo, Jianye Hao, Jiankang Deng \\
  {\normalfont MVP Lab, Imperial College London \quad King's College London} \\
  {\normalfont\url{https://PACE-embodied-robotics.github.io}}
}

\begin{document}

\maketitle
\vspace{-20pt}
\begin{center}
    \centering
    \captionsetup{type=figure}
    \includegraphics[width=\linewidth]{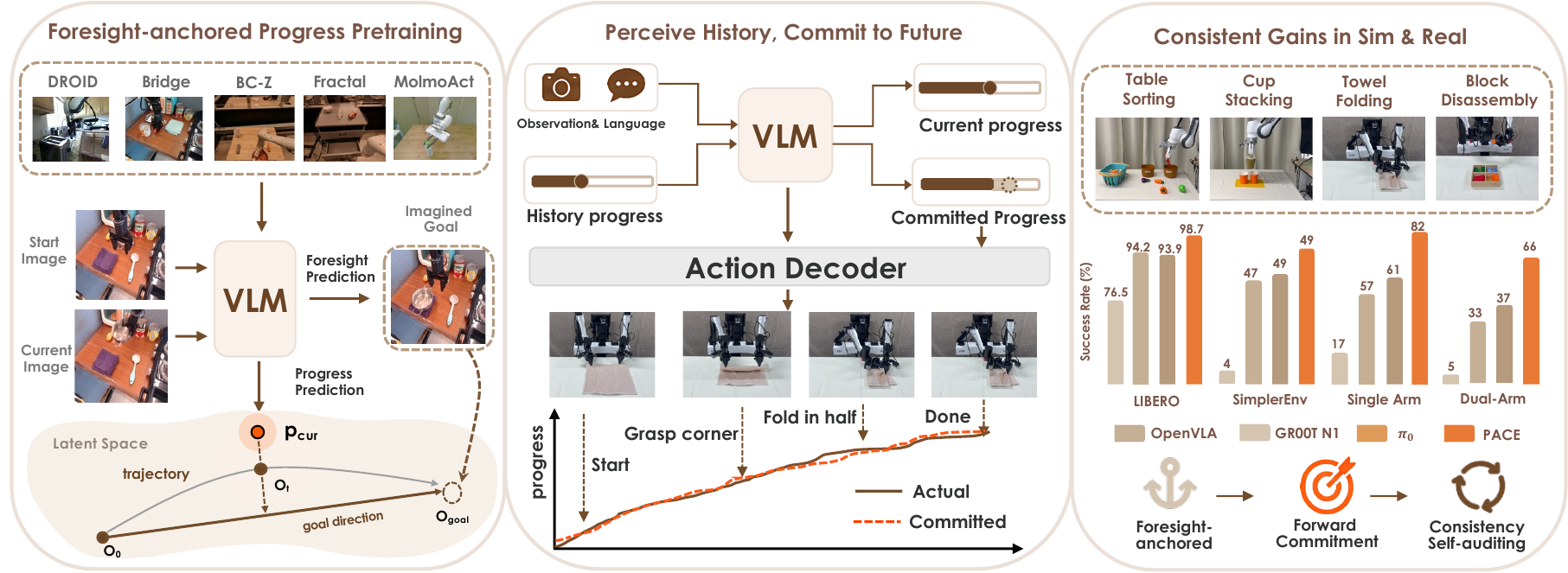}
    \vspace{-0.8em}
    \captionof{figure}{
    \textbf{Overview of \method{},} which actively internalizes progress as an interface bridging commitment and execution. The model predicts a foresight and its anchored progress, then extends with historical and forward increments, to equip policy with a calibrated  \emph{pace} sense for long-horizon tasks.
    }
    \label{fig:overall_introduction}
\end{center}

\begin{abstract}

Vision-language-action (VLA) models have made rapid progress in robotic manipulation, yet the policy acts with no sense of the \emph{pace} at which its own execution unfolds, whether it is advancing, stalling, or has quietly gone wrong, especially for long-horizon tasks.
Recent methods supply progress through external reward models or as an auxiliary prediction inside the policy, but the signal runs alongside action generation rather than actively shaping it.
Moreover, progress is inherently tied to the terminal state, making estimation fragile when the policy lacks an internal awareness of where the task should end.
To this end, we propose \textbf{\method{}}, which actively internalizes task progress as a predictive interface bridging commitment and execution, equipping the policy with a calibrated sense of the \emph{pace} at which it advances toward task completion.
Specifically, we first equip the VLA with a \emph{foresight anchor}, a predicted terminal representation from observation and instruction, from which progress emerges as a geometric projection. Building on this anchor, the model perceives a compact past–present–future progress state capturing \emph{how much the last step advanced}, \emph{how far execution has come}, and \emph{how far the next step should go}. This predicted progress further actively conditions the action decoder to guide the prediction, while the gap between committed and realized increments provides a built-in consistency check for lightweight failure detection.
Experiments across LIBERO, SimplerEnv, and real-world single-arm and
bimanual platforms show that \method{} achieves 98.7\% on LIBERO and
74\% on real-world manipulation, with consistent gains especially on
long-horizon tasks.
Robustness and stable generalization across
diverse scenarios further confirm the advantage of internalizing
progress within the policy, validating a calibrated sense of execution
pace as an effective paradigm for long-horizon robot control.

\end{abstract}

\section{Introduction}

Large-scale pretraining has substantially advanced robotic manipulation, enabling Vision-Language-Action (VLA) models to map multimodal observations and language instructions directly to robot actions~\cite{openvla,pi0,groot,univla}. These systems demonstrate strong semantic generalization on short-horizon tasks, yet long-horizon manipulation exposes a critical blind spot: current VLAs have no internal representation of task progress. Consider a robot instructed to ``open the drawer and place the bowl inside''. The policy generates plausible actions at every step, yet without knowing how far the overall task has progressed, it cannot tell whether it should still be reaching for the handle, has already opened the drawer, or needs to recover from a missed grasp. This lack of progress awareness compounds over long horizons, causing robots to repeat ineffective actions, switch subtasks prematurely, or continue executing long after the task has quietly derailed. Action supervision teaches which motor chunk follows an observation, but never explicitly teaches what task-level advancement that chunk should produce, leaving the policy without any sense of the \emph{pace} at which its own execution unfolds.

A growing body of work has begun to supply progress or evaluative signals to address this gap. \emph{External progress and reward models} such as RoboReward~\cite{roboreward}, Robometer~\cite{robometer}, TOPReward~\cite{topreward}, and Robo-Dopamine~\cite{robodopamine} train standalone estimators that score trajectories offline, producing dense labels for weighted behavioral cloning~\cite{sarm,topreward} or demonstration filtering.
Building on such estimators, \emph{external guidance methods} feed progress into action generation from outside the policy: the concurrent ProgressVLA~\cite{progressvla_arxiv} uses a trained progress classifier to steer diffusion sampling at inference, and EVOLVE-VLA~\cite{evolvevla} repurposes the VLAC critic~\cite{vlac} as a dense reward for test-time reinforcement learning. These approaches do shape actions through progress, but the signal originates from a separate model rather than from the policy's own forward pass. A third strategy moves the progress signal inside the model as an \emph{auxiliary prediction}. SeqVLA~\cite{seqvla} predicts subtask completion to trigger stage transitions, keeping progress at a coarse discrete level that cannot capture continuous advancement within a stage. PALM~\cite{palm} goes further by co-decoding a continuous progress value alongside actions within the same forward pass but the predicted progress does not re-enter the decoder to shape the action, leaving it a parallel output that the motor system cannot act on. Producing progress inside the model is a necessary step toward internalization, but until the signal actively participates in shaping which actions are generated, it remains an observation about execution rather than a force that drives it. This raises a fundamental question: \emph{Can a VLA learn to truly internalize task progress, perceiving it from observation and actively conditioning action generation on it?}

To this end, we propose \method{}, which actively internalizes task progress as a predictive interface bridging commitment and execution within the VLA. Our key insight is that a robot cannot gauge how far it has come without first forming an internal representation of where the task is going. We therefore equip the VLA with a \emph{foresight anchor}, a predicted terminal-state representation derived from observation and language instruction alone, requiring no goal image or reference demonstration at inference. From this anchor, progress emerges as a geometric projection that grounds where execution stands on the start-to-goal axis. Building on this foresight-anchored progress, the model perceives a compact past--present--future temporal state capturing \emph{how much the last step advanced}, \emph{how far execution has come}, and \emph{how far the next step should go}, equipping the policy with a calibrated sense of its own execution \emph{pace}. These progress variables directly condition the action generator, closing the perceive--commit--condition loop that distinguishes \method{} from methods that treat progress as a parallel output alongside actions~\cite{palm} or route it through an external classifier outside the policy forward pass~\cite{progressvla_arxiv}. The same forward commitment also yields a built-in consistency check at inference, where the gap between committed and realized increments exposes emerging failures without any additional learned component.
Comprehensive evaluations across LIBERO, SimplerEnv, and real-world single-arm and bimanual platforms show that \method{} achieves 98.7\% on LIBERO and 74\% on real-world tasks, substantially outperforming strong VLA baselines, with the internalization advantage persisting under distribution shift and the commit-realize gap providing reliable failure detection at zero additional cost.
Our contributions are summarized as follows:
\begin{itemize}[leftmargin=*]
\item We propose \method{}, a VLA framework that internalizes task progress as a predictive interface by predicting a foresight anchor and deriving anchored progress as a geometric projection, equipping the policy with a calibrated sense of execution \emph{pace} for long-horizon manipulation tasks.
\item We design a perceive--commit--condition loop in which historical pace, current progress, and a forward commitment jointly condition action generation, closing the gap between progress perception and action so that progress actively shapes execution rather than running alongside it.
\item \method{} demonstrates substantial gains over strong VLA baselines
across diverse tasks and platforms, with robust progress internalization
that persists under distribution shift and a commit-realize progress gap
that serves as a built-in consistency check for potential execution failures.
\end{itemize}

\section{Related Work}

\textbf{VLA Models and Long-Horizon Control.} General-purpose VLA models map multimodal observations and language instructions to robot actions~\cite{openvla,pi0,groot,univla,octo,ni2026semanticvla}, but their policy interface remains agnostic to task-level advancement. Recent work addresses this from several angles: predicting goal images or subgoal frames to shorten planning horizons~\cite{susie,genima,ni2024generate,ni2024peria}, exposing chain-of-thought traces~\cite{cotvla} or spatial milestones~\cite{spr} as intermediate reasoning, learning future-facing representations through visual prediction or world models~\cite{vlaw,dreamzero}, aligning execution with reference demonstrations~\cite{scan,ddt}, and detecting subtask completion to trigger stage transitions~\cite{seqvla}. These methods collectively show that making temporal structure visible to the policy benefits long-horizon control, yet continuous task progress, a signal that directly reflects how far execution has advanced and how far it should go, remains underexplored as a policy interface. Our work addresses this gap by equipping the VLA with an explicit sense of execution \emph{pace}, where progress is perceived, committed to, and fed directly into action generation.

\textbf{Progress Estimation and Reward Models.} Dense evaluative signals have become an important complement to sparse success labels, with recent work approaching progress estimation from diverse angles~\cite{r2vlm,victor}. Embedding-based methods such as
VIP~\cite{vip}, LIV~\cite{liv}, R3M~\cite{r3m}, and
DINOv2~\cite{dinov2}  learn visual representations whose geometry correlates with task advancement, measuring progress as distance to a goal state in a learned latent space.
VLM-based estimators scale this idea beyond fixed visual encoders:
TOPReward~\cite{topreward} extracts progress from token probability
distributions without additional training, while
Robo-Dopamine~\cite{robodopamine} distills process-level supervision
from step-aware multi-view annotations. Trained on large-scale
trajectory data, RoboReward~\cite{roboreward} and
Robometer~\cite{robometer} fine-tune vision-language models such as Qwen3VL~\cite{qwen3vl} into
general-purpose reward predictors that transfer across embodiments,
while VLAC~\cite{vlac} learns a vision-language-action critic for
scalar progress regression.
Despite
their diversity, all these methods estimate progress through a
standalone model and deliver it to the policy as an external signal,
never integrating it into the action-generation pathway itself. Our
progress interface can leverage any of these estimators as a
supervision source while internalizing the resulting signal within the
VLA's own forward pass.

\textbf{Progress-Informed Robot Learning.}
Given a progress or reward signal, a natural question is how best to
couple it with the policy. Offline methods such as SARM~\cite{sarm}
and advantage-weighted behavioral cloning with
TOPReward~\cite{topreward} use progress to weight or filter
demonstrations before training, improving data quality but leaving the policy unaware
of progress at inference. External guidance methods feed progress into
action generation from outside the policy, where
ProgressVLA~\cite{progressvla_arxiv} steers diffusion sampling
through a progress classifier, EVOLVE-VLA~\cite{evolvevla}
repurposes the VLAC critic~\cite{vlac} as a dense reward for
test-time reinforcement learning, and RoVer~\cite{rover}, RoboMonkey~\cite{robomonkey}, and
FPC-VLA~\cite{fpcvla} apply learned reward models or error detectors~\cite{aed} as
inference-time verifiers. Moving inside the model,
PALM~\cite{palm} jointly decodes actions and a progress value, yet
progress remains a co-decoded output that does not re-enter action generation as an explicit
conditioning. Our framework \method{} closes this gap by fully internalizing
progress within a single forward pass, where the model predicts a
foresight anchor, perceives progress as a geometric projection onto
it, commits to a forward increment, and conditions action generation
on both, while the same commitment yields a built-in consistency
signal that compares realized progress against the policy's own
prediction, especially for long-horizon tasks.

\section{Method}

\method{} turns task progress into an internal predictive interface that bridges perception and action within the VLA. The policy perceives its current progress from observation,
commits to a forward increment, and conditions its own actions on both,
all within a single forward pass. We build this interface in four
sections. Section~\ref{sec:foresight} trains a foresight anchor and reads current
progress \(p_{\text{cur}}\) as a geometric projection onto it.
Section~\ref{sec:commit} extends this static readout with a realized
historical increment \(\Delta p_{\text{prev}}\) and a forward commitment
\(\Delta p_{\text{cur}}\), forming a compact past--present--future
interface.
Section~\ref{sec:condition} feeds the interface into the action
generator, so progress shapes the next action chunk rather than running
alongside it.
Section~\ref{sec:audit} reuses the commitment at inference, where its
gap with the realized increment yields an execution-consistency signal
without any new learned component.

\begin{figure*}[t]
  \centering
  \includegraphics[width=1\columnwidth]{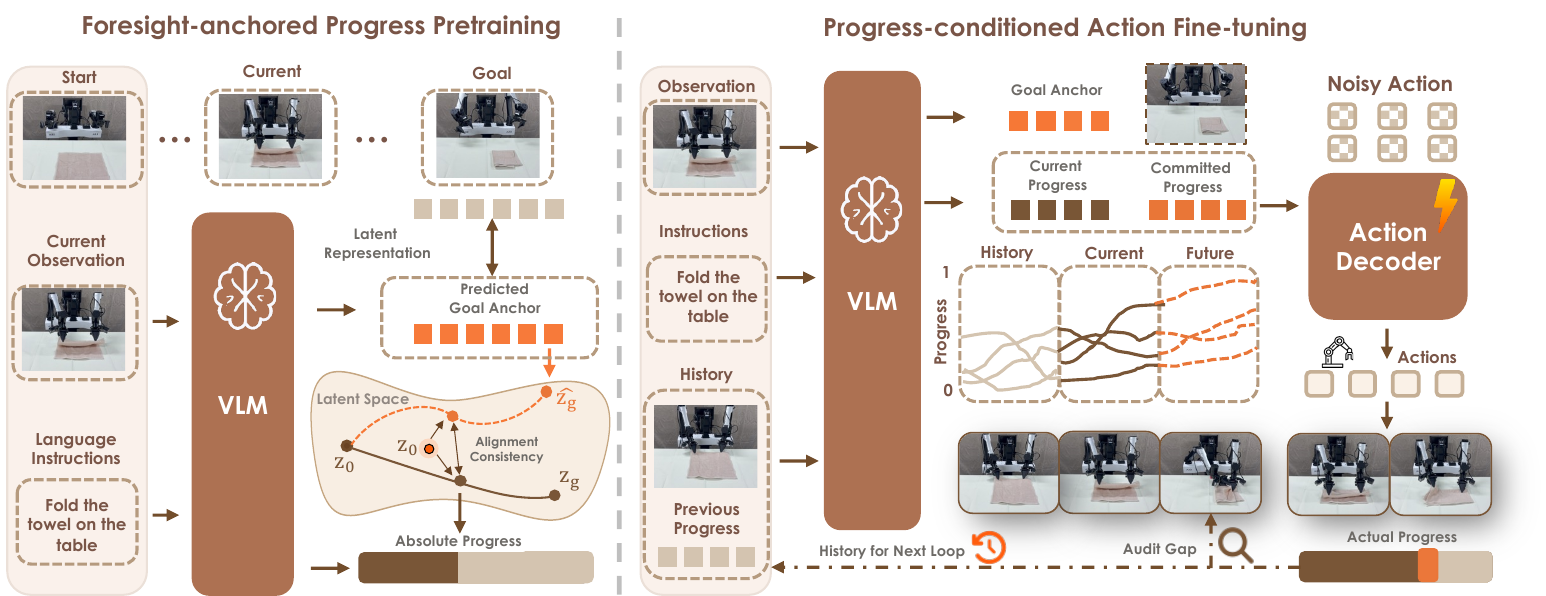}
  \caption{
\textbf{Overview of \method{}}, which internalizes progress
as an interface bridging perception and action. The model first predicts a foresight
anchor and its anchored current progress, then extends with
historical and forward increments to condition action prediction on a
unified past--present--future view, while the commit-realize gap doubles as a lightweight inference-time audit.
  }
    \label{fig:overall_framework}
    \vspace{-12pt}
  \end{figure*}

\subsection{Foresight-Anchored Progress Pretraining}
\label{sec:foresight}
\vspace{-6pt}

Progress is inherently a relative quantity that measures how far
execution has advanced between a known start and a known goal. Without an
internal goal representation, the VLA has no stable reference against
which to anchor a progress reading, and the resulting prediction becomes
fragile, sensitive to variation in pace, viewpoint, or initial
configuration that a goal-anchored measure would absorb. We therefore
equip the VLA with a \emph{foresight anchor}, a predicted representation of
the task's terminal visual state from the current observation and
language instruction, which supplies the stable reference from which progress emerges as a geometric projection onto
the start-to-anchor direction in latent space. The anchor and progress readout are
produced together in a single forward pass.

\textbf{Foresight anchor prediction.}
We append $K$ learnable query tokens $q_{\text{goal}}$ to the
VLA input sequence. Their layer-18 hidden states are mean-pooled and
projected through an MLP head to a predicted terminal embedding
$\hat{z}_g \in \mathbb{R}^d$, supervised against the frozen visual
embedding of the goal frame:
\begin{equation}
\mathcal{L}_{\mathrm{goal}} \;=\; \big\|\hat{z}_g - f_\psi(o_g)\big\|_2^2,
\end{equation}
where $f_\psi$ is a frozen visual encoder. During training,
$\mathcal{L}_{\mathrm{goal}}$ shapes the query read-outs toward
representations that track proximity to task completion, making
intermediate states easier to localize along the task-specific progress
direction. At inference, the anchor is re-predicted at each step from
observation and language alone, requiring no goal image, and provides a
consistent reference frame for progress computation throughout the
rollout.

\textbf{Foresight-anchored progress.}
With the anchor in hand, progress reduces to a single geometric
operation. For a tuple $(o_s, o_t, o_g)$, the progress of $o_t$ is the
signed projection of its frozen embedding onto the start-to-goal
displacement,
\begin{equation}
p(z;\, z_s, z_g) \;=\;
\frac{\langle z - z_s,\; z_g - z_s\rangle}{\|z_g - z_s\|_2^2},
\qquad z_i = f_\psi(o_i),
\end{equation}
yielding a geometric ground truth $p_t^{\mathrm{gt}} = p(z_t;\, z_s, z_g)$
that reads exactly $0$ at the start and $1$ at the goal by construction;
intermediate frames can project outside this range, so the target is
clamped to $[0,1]$ (Appendix~\ref{app:target_construction}). This projection captures signed
displacement along the start-to-goal direction in latent space,
reflecting both direction and magnitude of advancement regardless of
trajectory duration.
We additionally train a scalar readout head on a dedicated query token
$q_p$ to predict $p_t^{\mathrm{pred}}$ directly from the VLA hidden
state, supervised by
$\mathcal{L}_{\mathrm{progress}} = \|p_t^{\mathrm{pred}} -
p_t^{\mathrm{gt}}\|_2^2$.
Since the deployed policy sees only its own $\hat{z}_g$ rather than the
true goal frame, the effective target shifts to
$p_t^{\mathrm{anchor}} = p(z_t;\, z_s, \hat{z}_g)$; a consistency loss
$\mathcal{L}_{\mathrm{cons}} = \|p_t^{\mathrm{pred}} -
p_t^{\mathrm{anchor}}\|_2^2$
ties the readout to this projection, keeping it calibrated to the
geometry downstream conditioning relies on. The Stage~1 objective is
\begin{equation}
\mathcal{L}_{\mathrm{pretrain}} \;=\;
\mathcal{L}_{\mathrm{goal}}
\;+\; \lambda_p\, \mathcal{L}_{\mathrm{progress}}
\;+\; \lambda_c\, \mathcal{L}_{\mathrm{cons}}.
\end{equation}
To expose the model to diverse partial-task prefixes that share the
same endpoint, we augment each demonstration by sampling tuples
$(o_s, o_t, o_g)$ with $s \leq t \leq T$, where $o_s$ varies while
$o_g$ remains fixed. This stage requires only demonstration videos
paired with language instructions; no action labels are needed, making
it compatible with large-scale robot video datasets.

\subsection{Perceiving and Committing Progress}
\label{sec:commit}
\label{sec:readout}

The progress reading $p_{\mathrm{cur}}$ locates the current observation
along the start-to-goal direction in latent space, providing an absolute
measure of task advancement. This localization is a necessary first
step, but it leaves a critical gap: the same value of
$p_{\mathrm{cur}}$ can arise from steady advancement, a sudden subtask
transition, or recovery from a prior regression, yet each of these
situations calls for a different motor response. Without knowing the
recent execution rhythm or the intended near-future advancement, the
policy cannot distinguish them and risks acting on an ambiguous signal.
Absolute progress tells the policy \emph{where the task stands}, but
long-horizon execution also requires knowing \emph{where it came from
last step} and \emph{how far the next step should go}. We therefore
extend the progress representation with two relative quantities that
together supply this missing temporal context.

\textbf{Historical pace.}
The absolute reading alone cannot tell whether the policy is steadily
advancing, has just broken through a plateau, or is recovering from a
regression. To supply this missing context, the model receives the
realized increment from the previous chunk,
$\Delta p_{\mathrm{prev}}(k) = p_{\mathrm{cur}}(k) -
p_{\mathrm{cur}}(k{-}1)$, as an observed scalar that captures how much
the last action actually changed the task state on the
foresight-anchored scale. Its sign and magnitude reveal the local
execution dynamics: a positive increment after a flat stretch signals
resumed advancement, while a negative value flags temporary regression
from a corrective motion. Because $\Delta p_{\mathrm{prev}}$ is
computed directly from consecutive geometric projections rather than
predicted, it stays on the same
foresight-anchored scale at both training and inference, where it is
fed as a scalar token to the next forward pass.

\textbf{Forward commitment.}
Where $p_{\mathrm{cur}}$ and $\Delta p_{\mathrm{prev}}$ capture where
the task stands and how it got there, the forward commitment
$\Delta p_{\mathrm{cur}}(k)$ looks ahead, declaring how much the next
chunk should advance before the action executes. This transforms
progress from a passive reading into an active signal that the model
must subsequently deliver on. By staking an explicit claim about
intended advancement before acting, the model binds its progress
perception to the motor commands it generates, creating a verifiable
link between plan and execution. A dedicated query token $q_{\Delta p}$
produces $\Delta p_{\mathrm{cur}}^{\mathrm{commit}}$ from the VLA
hidden state, supervised by the expert's realized next increment:
\begin{equation}
\mathcal{L}_{\mathrm{commit}} \;=\;
\big\|\Delta p_{\mathrm{cur}}^{\mathrm{commit}}
- (p_{k+1}^{\mathrm{gt}} - p_k^{\mathrm{gt}})\big\|_2^2.
\end{equation}
The committed increment conditions the action decoder toward the
declared advancement, and once the chunk completes, its gap with the
realized increment exposes emerging failures without any additional
model. Negative commitments are naturally accommodated, allowing the
policy to plan corrective motions such as regrasping that temporarily
reduce progress.
Together, the absolute reading $p_{\mathrm{cur}}$ and the two relative
increments $\Delta p_{\mathrm{prev}}$, $\Delta p_{\mathrm{cur}}$ form
a minimal past--present--future progress interface that the VLA reads
and produces in a single forward pass, equipping the action decoder
with a unified view of where execution has been, where it stands, and
where it intends to go.

\vspace{-4pt}
\subsection{Progress-Conditioned Action Generation}
\label{sec:condition}
\vspace{-6pt}
The progress interface is useful only if it can shape what the policy
does next. At each chunk, the VLA backbone produces a hidden
representation $\mathbf{z}_k$ from observation history and language
instruction, but this context carries no awareness of how far the task
has progressed. We bridge this gap by projecting three progress signals through
embedding MLPs and prepending them as conditioning tokens to the
action DiT, so that perceived progress directly shapes the
generated actions,
\begin{equation}
A_k \sim \pi_\theta\!\bigl(\,\cdot \mid \mathbf{z}_k,\;
\phi_g(\hat{z}_g),\;
\phi_p(p_{\mathrm{cur}}),\;
\phi_\Delta(\Delta p_{\mathrm{cur}})\bigr),
\end{equation}
where $A_k = (a_{kH}, \dots, a_{(k+1)H-1})$ is the next action chunk
generated via flow matching. The three tokens ground the generator with
$\hat{z}_g$ anchoring it to the predicted task endpoint,
$p_{\mathrm{cur}}$ situating the current chunk along the start-to-goal
direction, and $\Delta p_{\mathrm{cur}}$ declaring how much this chunk
should advance, ensuring that action generation reflects the policy's
own progress pace.

To preserve the geometric calibration established in Stage~1, the
progress scalars are detached before entering the conditioning MLPs,
preventing the flow-matching loss from back-propagating into the
readout heads. The conditioning MLPs are zero-initialized, allowing
the action DiT to converge under its standard objective before
absorbing progress information. The Stage~2 objective
$\mathcal{L}_{\mathrm{stage2}} =
\mathcal{L}_{\mathrm{flow}} + \lambda_{\Delta}\,\mathcal{L}_{\mathrm{commit}} +
\lambda_{\mathrm{aux}}\,\mathcal{L}_{\mathrm{pretrain}}$
combines flow matching with continued progress supervision (Eq.~3),
keeping the readout heads calibrated as the backbone adapts. This
read-then-condition design separates \method{} from methods that treat
progress as a parallel output alongside actions~\cite{palm} or as
guidance from an external classifier outside the policy forward
pass~\cite{progressvla_arxiv}. In \method{}, progress is first read
out as a calibrated variable and then re-injected into action generation.

\vspace{-10pt}
\begin{figure}[t]
    \centering
    \includegraphics[width=0.96\linewidth]{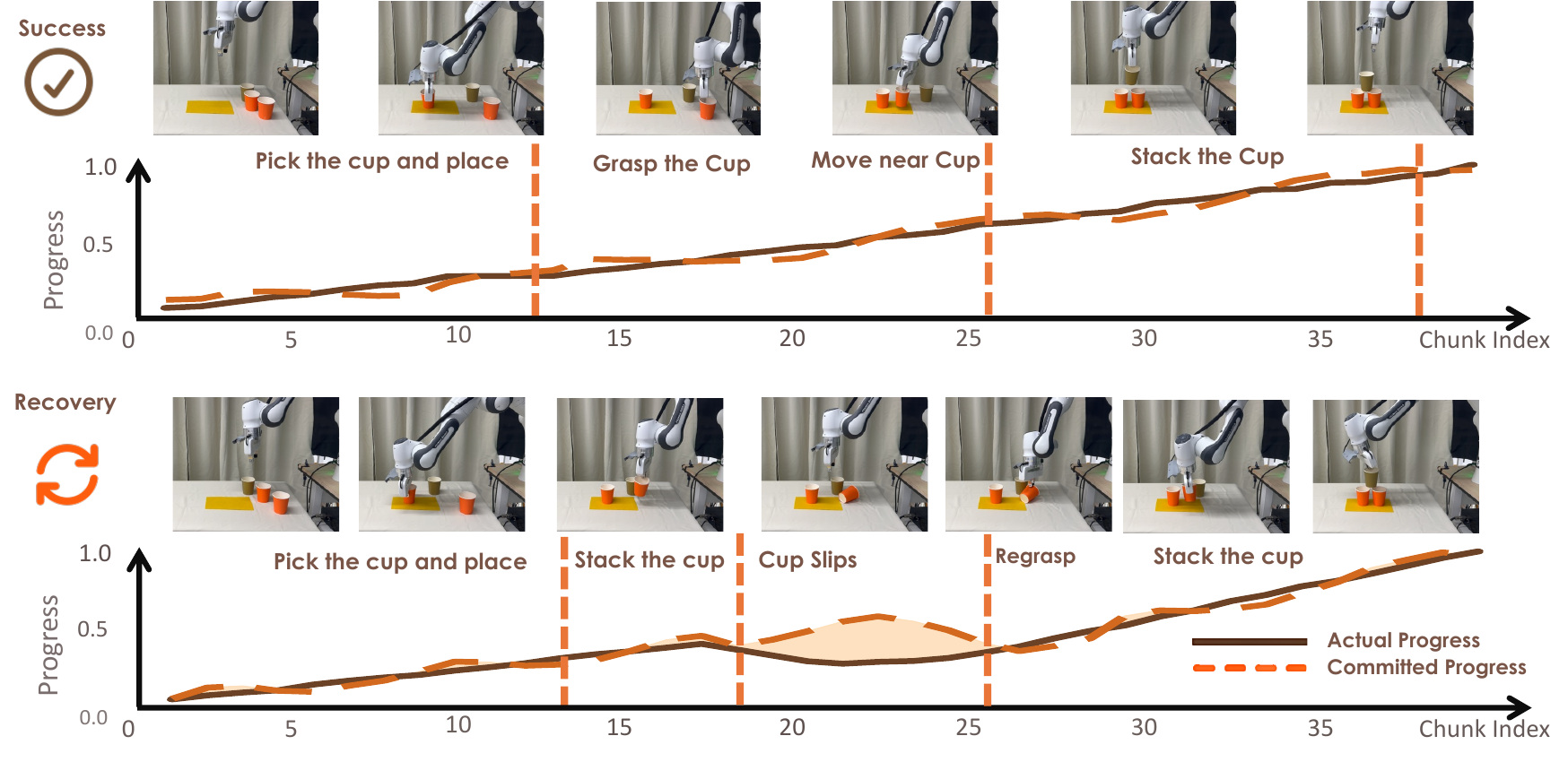}
    \vspace{-10pt}
    \caption{\textbf{Commitment verification examples.}
    \emph{Top:} a successful trial where committed and realized progress track closely.
    \emph{Bottom:} a recovery trial where the cup slips at $k{=}18$. The committed curve keeps rising while realized progress stalls, and the residual closes once the regrasp succeeds.}
    \label{fig:audit_qualitative}
\vspace{-16pt}
\end{figure}

\subsection{Commitment Verification at Inference}
\label{sec:audit}
\vspace{-6pt}

Every forward commitment is a testable prediction. The model declares
$\Delta p_{\mathrm{cur}}^{\mathrm{commit}}(k)$ before chunk $k$
executes, and the realized increment
$\Delta p_{\mathrm{cur}}^{\mathrm{actual}}(k) = p_{k+1} - p_k$
becomes observable once the next observation arrives. Their difference
defines the audit residual,
\begin{equation}
\Delta p_{\mathrm{audit}}(k) =
\Delta p_{\mathrm{cur}}^{\mathrm{actual}}(k)
- \Delta p_{\mathrm{cur}}^{\mathrm{commit}}(k),
\label{eq:audit}
\end{equation}
which measures the coherence between what the policy intended and what
execution produced, requiring no additional learned component beyond
the progress interface already in place. Under normal execution the
policy maintains consistent commitments, intending to advance and
delivering accordingly. When execution encounters an unexpected
disturbance, such as a grasp slip or external perturbation, the
commitment head continues to predict the advancement it expects, while
the realized progress reflects what truly occurred. The residual thus
grows precisely when the policy's intended trajectory diverges from
the physical outcome, a reliable hallmark of emerging failure. Individual commitments carry prediction variance
that can spike the per-step residual even during successful execution,
making single-step detection prone to false alarms. We therefore
accumulate $|\Delta p_{\mathrm{audit}}|$ over a sliding window of $W$
chunks and flag potential failures only when the windowed average
exceeds a threshold $\tau$, absorbing transient noise while preserving
sustained deviations. Our framework \method{} thus gains a form of execution
self-awareness, recognizing when its own actions fail to produce the
expected advancement without requiring any external evaluator.

\vspace{-10pt}
\section{Experiments}
\vspace{-6pt}

We conduct experiments across simulation benchmarks and real-world single-arm and bimanual platforms to investigate five properties of the progress interface.
\textit{\textbf{Progress effectiveness}} on simulation and real-world platforms
reveals consistent gains on long-horizon tasks
(Sections~\ref{sec:sim_eval},~\ref{sec:real_eval}).
\textit{\textbf{Progress internalization}} ablations show that conditioning on
progress outperforms passive prediction and that the foresight anchor
produces calibrated, phase-sensitive signals
(Sections~\ref{sec:ablation},~\ref{sec:signal_quality}).
\textit{\textbf{Progress consistency}} through the commit-realize gap exhibits strong
correlation with execution failure, providing a lightweight self-monitoring
signal at zero additional cost (Section~\ref{sec:audit_eval}).
\textit{\textbf{Progress robustness}} under distribution shift confirms the
internalization advantage on generalization (Section~\ref{sec:generalization}).
\textit{\textbf{Progress source compatibility}} shows that the interface works with alternative progress sources, whose quality modulates the gain (Section~\ref{sec:source_main}).

\vspace{-10pt}
\begin{table*}[t]
\centering
\vspace{-0.24in}
\caption{\textbf{Performance comparison on simulators.}
Underlined scores mark the best results excluding \method{},
daggered entries are finetuned from publicly released weights,
and – denotes methods whose official weights are not released for finetuning on the corresponding benchmark.}
\label{tab:sim_main_compact_pink}
\scriptsize
\setlength{\tabcolsep}{3.5pt}
\renewcommand{\arraystretch}{0.72}
\newcommand{\dagmark}{\rlap{$^{\dag}$}}
\begingroup
\arrayrulecolor{progWarmRule}
\resizebox{\textwidth}{!}{%
\begin{tabular}{lccccc c|ccccc c}
\toprule
\multirow{2}{*}{\textbf{Method}} & \multicolumn{6}{c|}{\textbf{LIBERO (Franka)}} & \multicolumn{6}{c}{\textbf{SimplerEnv (WidowX)}} \\
\cmidrule(lr){2-7}\cmidrule(lr){8-13}
& Spatial & Object & Goal & Long & Avg. & Rank & Spoon & Carrot & Block & Eggplant & Avg. & Rank \\
\midrule
Octo~\cite{octo}       & 78.9 & 85.7 & 84.6 & 51.1 & 75.1 & 13 & 12.5 & 8.3  & 0.0  & 43.1 & 16.0 & 10 \\
OpenVLA~\cite{openvla} & 84.7 & 88.4 & 79.2 & 53.7 & 76.5 & 12 & 12.5 & 0.0  & 0.0  &  4.1 &  4.2 & 11 \\
SpatialVLA~\cite{spatialvla} & 88.2 & 89.9 & 78.6 & 55.5 & 78.1 & 11 & 16.7 & 25.0 & 29.2 & \underline{100.0} & 42.7 & 7 \\
CogACT~\cite{cogact} & 96.8\dagmark & 98.4\dagmark & 89.8\dagmark & 89.2\dagmark & 93.6\dagmark & 7 & 71.7 & 50.8 & 15.0 & 67.5 & 51.3 & 4 \\
GR00T N1~\cite{groot}  & 94.4 & 97.6 & 93.0 & 90.6 & 93.9 & 6 & 59.5 & 43.0 & 45.0 & 48.5 & 49.0 & 5 \\
$\pi_0$~\cite{pi0}     & 96.8 & 98.8 & \underline{95.8} & 85.2 & 94.2 & 5 & 49.1 & 20.0 & 36.6 & 82.5 & 47.1 & 6 \\
UniVLA~\cite{univla} & 96.5 & 96.8 & 95.6 & 92.0 & 95.2 & 3 & 41.6 & 29.2 & 4.2 & 50.0 & 31.3 & 9 \\
InternVLA-M1~\cite{internvla_m1} & \underline{98.0} & \underline{99.0} & 93.8 & \underline{92.6} & \underline{95.9} & 2 & \underline{87.5} & \underline{67.9} & 31.3 & \underline{100.0} & \underline{71.7} & 2 \\
MolmoAct~\cite{molmoact} & 87.0 & 95.4 & 87.6 & 77.2 & 86.6 & 9 & 70.3 & 50.0 & \underline{45.3} & 60.0 & 51.4 & 3 \\
ProgressVLA~\cite{progressvla_arxiv} & 88.2 & 96.4 & 87.2 & 66.2 & 84.5 & 10 & -- & -- & -- & -- & -- & -- \\
SPR~\cite{spr} & 93.2 & 95.4 & 93.2 & 85.4 & 91.8 & 8 & 33.3\dagmark & 16.7\dagmark & 25.0\dagmark & 70.8\dagmark & 36.5\dagmark & 8 \\
PALM~\cite{palm}       & 95.2 & 96.7 & 94.3 & 91.8 & 94.5 & 4 & -- & -- & -- & -- & -- & -- \\
\rowcolor{progWarmHL}
\textbf{\method{} (Ours)} & \textbf{99.0} & \textbf{99.8} & \textbf{97.8} & \textbf{98.0} & \textbf{98.7} & \textbf{1} & \textbf{87.5} & \textbf{79.2} & \textbf{33.3} & \textbf{100.0} & \textbf{75.0} & \textbf{1} \\
\bottomrule
\end{tabular}}
\arrayrulecolor{black}
\endgroup
\vspace{-18pt}
\end{table*}

\subsection{Simulation Benchmarks}
\vspace{-6pt}
\label{sec:sim_eval}

We evaluate on two complementary simulation suites.
LIBERO~\cite{libero} provides language-conditioned manipulation across
spatial, object, goal, and long-horizon task variations on Franka.
SimplerEnv~\cite{simplerenv} probes cross-domain robustness through
visual appearance shifts on short-horizon WidowX tasks.

\noindent\textbf{LIBERO.}
We fine-tune a single checkpoint jointly across all four suites and
evaluate over 500 trials with randomized initial states.
As shown in Table~\ref{tab:sim_main_compact_pink}, \method{} achieves
98.7\% average success rate, ranking first across all four suites.
Unlike $\pi_0$ and GR00T N1 with no explicit
progress sense, \method{} equips the action decoder with a
calibrated progress signal to guide the execution.
PALM co-predicts progress but does not channel it back as an explicit condition, and \method{} highlights the value of actively
conditioning actions on progress.
ProgressVLA~\cite{progressvla_arxiv}
utilizes progress to guide diffusion sampling, but through a decoupled standalone
classifier, and \method{}'s advantage especially on the Long suite further confirms the effectiveness of
coupling progress with the VLA backbone.

\noindent\textbf{SimplerEnv.}
We evaluate on the WidowX suite in SimplerEnv across four tasks under
visual appearance shifts. \method{} achieves 75.0\% average success,
substantially outperforming the competitive baselines including $\pi_0$ and
GR00T~N1, demonstrating that progress awareness provides effective
guidance for manipulation under visual variation while preserving the underlying task advancement pace.
The performance advantage over other progress-aware
approaches further validates that actively internalizing
progress into the action generation loop is key to unlocking its full potential.

\vspace{-10pt}
\subsection{Real-World Evaluation}
\label{sec:real_eval}
\begin{figure*}[t]
    \centering
    \includegraphics[width=1\linewidth]{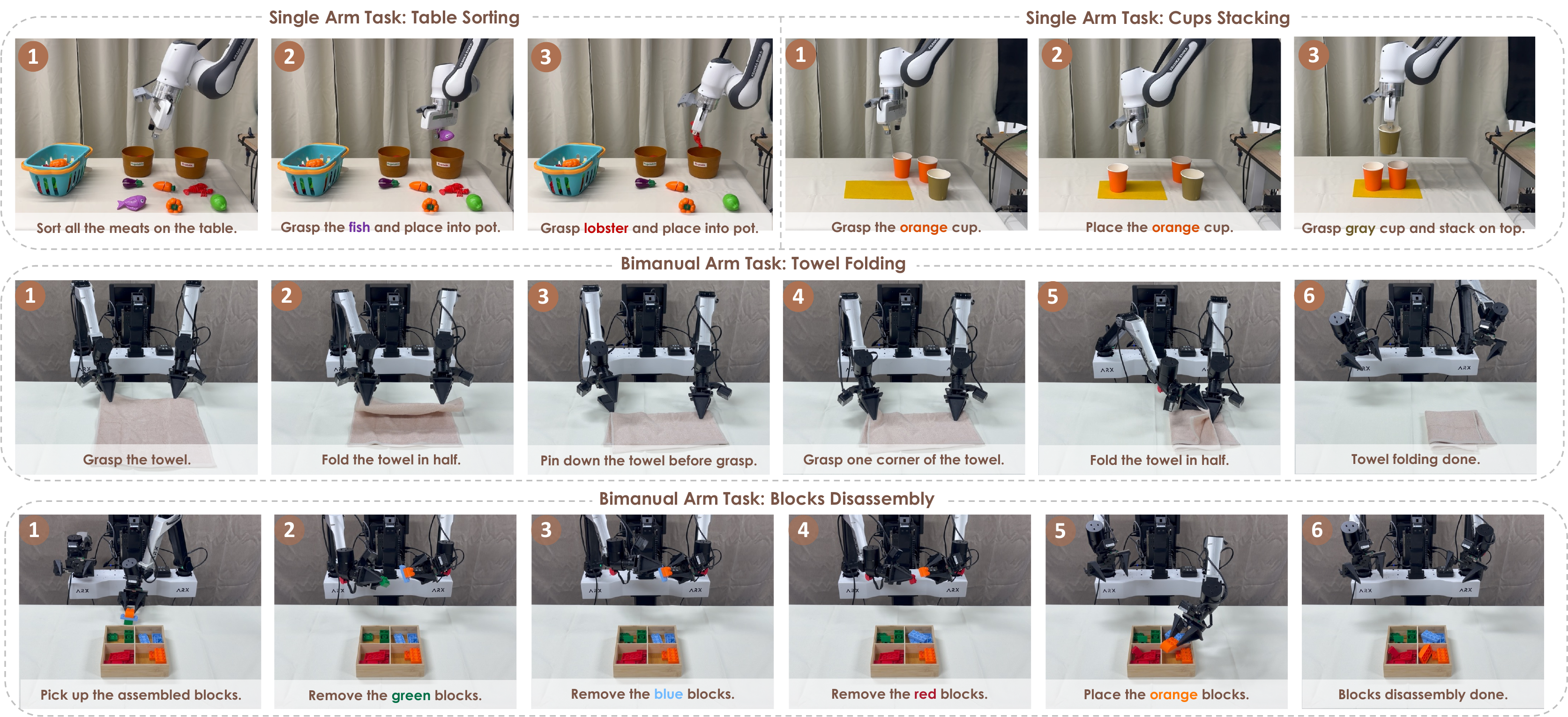}
    \vspace{-12pt}
    \caption{\textbf{Real-world robot experiments.} We evaluate \method{} on two real-world platforms including single-arm tasks (Table Sorting and Cup Stacking) and bimanual tasks (Towel Folding and Block Disassembly), demonstrating robust performance across diverse long-horizon scenarios.}
    \vspace{-16pt}
    \label{fig:real_experiments}
\end{figure*}

\vspace{-6pt}
\noindent\textbf{Experiment settings.}
\begin{wrapfigure}[12]{R}{0.49\textwidth}
\centering
\vspace{-0.18in}
\captionsetup{font=normalsize}
\captionof{table}{\textbf{Real-world performance.} Success rate (\%) on single-arm and bimanual tasks.}
\label{tab:real_main_pink}
\label{tab:real_main_compact_pink}
\label{tab:real_results}
\vspace{-0.1in}
\scriptsize
\begingroup
\renewcommand{\arraystretch}{0.85}
\setlength{\tabcolsep}{0.8pt}
\arrayrulecolor{progWarmRule}
\resizebox{0.96\linewidth}{!}{%
\begin{tabular}{l *{4}{c} c}
\toprule
\multirow{2}{*}{\textbf{Policy}} & \multicolumn{2}{c}{\textbf{Single-arm}} & \multicolumn{2}{c}{\textbf{Bimanual}} & \multirow{2}{*}{\textbf{Avg.}} \\
\cmidrule(lr){2-3}\cmidrule(lr){4-5}
& \makecell[c]{Table\\Sorting} & \makecell[c]{Cup\\Stacking} & \makecell[c]{Towel\\Folding} & \makecell[c]{Block\\Disasm.} & \\
\midrule
OpenVLA~\cite{openvla}      & 22 & 12 & 6  & 4  & 11 \\
SpatialVLA~\cite{spatialvla}& 30 & 20 & 8  & 6  & 16 \\
UniVLA~\cite{univla}        & 46 & 34 & 18 & 10 & 27 \\
SPR~\cite{spr}              & 50 & 38 & 22 & 14 & 31 \\
$\pi_0$~\cite{pi0}          & 62 & 52 & 38 & 28 & 45 \\
GR00T~N1~\cite{groot}       & 66 & 56 & 42 & 32 & 49 \\
\midrule
\rowcolor{progWarmHL}
\textbf{\method{} (Ours)}           & \textbf{86} & \textbf{78} & \textbf{68} & \textbf{64} & \textbf{74} \\
\bottomrule
\end{tabular}}
\arrayrulecolor{black}
\endgroup
\vspace{-0.30in}
\end{wrapfigure}
We deploy \method{} on two physical platforms covering four tasks that
each stress a different aspect of progress-aware control
(Figure~\ref{fig:real_experiments}).
Single-arm experiments use a Franka Research~3 with two RealSense D435
cameras on \emph{Table Sorting}, which organizes scattered objects into
designated categories across sequential subtasks, and \emph{Cup
Stacking}, which builds a two-layer pyramid from three cups requiring
sustained alignment.
Bimanual experiments use a pair of ARX Lift2S arms with two RGB cameras
on \emph{Towel Folding}, which grasps and folds a deformable cloth
through multiple folding stages, and \emph{Block Disassembly}, which
separates interlocking blocks and sorts them into color-coded
compartments.
All models run on a single NVIDIA RTX 5090 GPU.
We collect 60 teleoperated demonstrations per task and evaluate
over 50 rollouts per method.

\noindent\textbf{Results.}
As shown in Table~\ref{tab:real_results}, \method{} achieves 74.0\%
average success across all four tasks, substantially outperforming all
baselines. Progress-aware methods such as SPR~\cite{spr} and \method{}
consistently outperform direct action prediction models including
OpenVLA, SpatialVLA, and UniVLA, confirming the importance of progress
awareness for long-horizon manipulation. Among progress-aware
approaches, SPR exposes spatial milestones as intermediate planning
targets but does not feed progress back to condition action generation,
and the gap to \method{} highlights the value of actively routing progress through the policy forward pass. Compared to $\pi_0$ and
GR00T~N1, \method{} achieves consistent gains by equipping the action
decoder with a calibrated progress signal, with the advantage most
pronounced on bimanual tasks where temporary regression from regrasping
or alignment plateaus compounds errors in policies that lack an
explicit sense of intended advancement and cannot distinguish
planned retreat from genuine stalling.

\vspace{-10pt}
\subsection{The Effectiveness of Progress Internalization}
\label{sec:ablation}
\begin{wrapfigure}[16]{r}{0.46\textwidth}
  \centering
  \vspace{0pt}
  \includegraphics[width=0.88\linewidth]{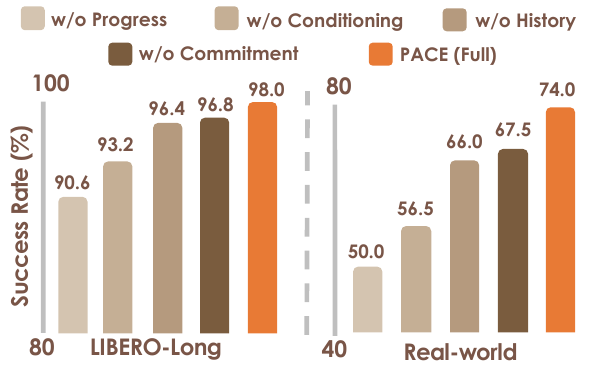}
  \vspace{-0.05in}
  \caption{\textbf{Ablation of the progress interface.} Isolating each component separately to verify the effectiveness of progress genuinely internalized into action generation.
  }
  \label{fig:progress_ablation}
  \vspace{-0.30in}
\end{wrapfigure}

\vspace{-6pt}
To investigate whether the progress interface is genuinely internalized into the action loop, we ablate \method{} by removing one component at a time while keeping the backbone, training data, and action decoder identical across all variants (Figure~\ref{fig:progress_ablation}). The most revealing variant is \emph{co-decode}, which still perceives and predicts progress through the same readout heads
but never feeds it into the action decoder. This single change costs 4.8\% in simulation and over 17\% on real robots, even though the predicted signal is identical, confirming that progress merely co-decoded alongside actions provides substantially weaker guidance than progress that explicitly shapes action generation. Removing the forward commitment while retaining perception and history costs a further 6.5\% on real tasks, and removing history produces an even larger drop of 8.0\%, indicating that temporal context from both directions contributes and that knowing recent execution \textit{pace} matters. These ablations confirm that a VLA benefits from internalizing a complete sense of its own execution pace: \emph{where} it stands, \emph{how fast} it has been advancing, and \emph{what the next chunk should accomplish}.

\vspace{-6pt}
\subsection{The Accuracy of Anchoring Progress and Commitment Prediction}
\vspace{-6pt}
\label{sec:signal_quality}
\begin{wrapfigure}[9]{R}{0.42\textwidth}
  \centering
  \vspace{-0.14in}
  \captionsetup{font=normalsize}
  \captionof{table}{\textbf{Progress and commitment accuracy} on LIBERO-Long rollouts.}
  \label{tab:signal_quality}
  \vspace{-0.06in}
  \scriptsize
  \begingroup
  \renewcommand{\arraystretch}{0.76}
  \setlength{\tabcolsep}{3pt}
  \arrayrulecolor{progWarmRule}
  \resizebox{0.92\linewidth}{!}{%
  \begin{tabular}{l c c}
  \toprule
  \textbf{Variant} & $p_\mathrm{cur}$ & $\Delta p_\mathrm{cur}$ \\
  \midrule
  \rowcolor{progWarmHL}
  \textbf{\method{} (full)} & \textbf{0.041} & \textbf{0.021} \\
  \quad w/o foresight anchor & 0.173 & 0.068 \\
  \quad w/o Stage\,1 pretrain & 0.092 & 0.044 \\
  \quad w/o $\mathcal{L}_\mathrm{cons}$ & 0.063 & 0.029 \\
  \quad w/o history $\Delta p_\mathrm{prev}$ & 0.041 & 0.038 \\
  \bottomrule
  \end{tabular}}
  \arrayrulecolor{black}
  \endgroup
  \vspace{-0.30in}
  \end{wrapfigure}

We further investigate whether the predicted progress signals are themselves accurate.
\method{} produces two quantities at each chunk, an \emph{absolute} progress reading $p_\mathrm{cur}$ that locates execution on the start-to-goal axis and a \emph{relative} commitment $\Delta p_\mathrm{cur}$ that predicts how much the next chunk should advance, both evaluated against geometric ground truth from frozen DINOv2 projections on LIBERO-Long rollouts (Table~\ref{tab:signal_quality}).
Without the foresight anchor $\hat{z}_g$, the model must regress progress from a generic hidden state that lacks a task-specific reference, inflating $p_\mathrm{cur}$ MAE from $0.041$ to $0.173$, confirming that the anchor is central to stabilizing absolute progress estimation.
Skipping Stage~1 pretraining or removing $\mathcal{L}_\mathrm{cons}$ produces intermediate degradation, indicating that both the anchor geometry and its alignment with the scalar readout contribute.
Removing the previous realized increment $\Delta p_\mathrm{prev}$ does not affect $p_\mathrm{cur}$ but nearly doubles $\Delta p_\mathrm{cur}$ MAE from $0.021$ to $0.038$, reflecting that predicting how far the next chunk should go naturally relies on knowing how far the last one did.
These results confirm that the progress interface not only improves task success but produces well-calibrated signals that the action decoder can reliably condition on.

\vspace{-10pt}
\subsection{The Consistency of Committed and Realized Progress}
\vspace{-6pt}
\label{sec:audit_eval}
We further evaluate whether the predicted absolute progress $p_\mathrm{cur}$ and the forward commitment $\Delta p_\mathrm{cur}$ can serve as failure detectors at different granularities.
At the trajectory level, a final $p_\mathrm{cur}$ that falls well short of~$1$ indicates task incompletion.
At the chunk level, we accumulate the deviation between
committed and realized increments over a sliding window of $W{=}3$ chunks, so that a sustained gap signals not only \emph{that} execution has derailed but \emph{when}. We compare against three heuristic baselines
\begin{wrapfigure}[11]{r}{0.44\textwidth}
  \vspace{-0.14in}
  \centering
  \captionsetup{font=normalsize}
  \captionof{table}{\textbf{Failure detection.} Trajectory-level and chunk-level AUROC\,$\uparrow$ on human-annotated rollouts.}
  \label{tab:audit_auroc}
  \vspace{-0.06in}
  \scriptsize
  \begingroup
  \renewcommand{\arraystretch}{0.76}
  \setlength{\tabcolsep}{3pt}
  \arrayrulecolor{progWarmRule}
  \resizebox{0.96\linewidth}{!}{%
  \begin{tabular}{l c c c}
  \toprule
  \textbf{Detector} & \textbf{Latency} & \textbf{Traj.} & \textbf{Chunk} \\
  \midrule
  Low $p_\mathrm{cur}$          & -- & 0.72 & 0.65 \\
Neg.\ realized $\Delta p$     & -- & 0.78 & 0.71 \\
Monotonicity violation         & -- & 0.80 & 0.74 \\
  \midrule
  RoboReward~\cite{roboreward}    & +65\,ms & 0.85 & 0.78 \\
  Robometer~\cite{robometer}      & +70\,ms & 0.87 & 0.81 \\
  \midrule
  \rowcolor{progWarmHL}
  \textbf{Accum.\ $|\Delta p_\mathrm{audit}|$ (ours)} & +2\,ms & \textbf{0.92} & \textbf{0.85} \\
  \bottomrule
  \end{tabular}}
  \arrayrulecolor{black}
  \endgroup
  \vspace{-0.34in}
  \end{wrapfigure}
 on human-annotated rollouts from LIBERO and real-world tasks (Table~\ref{tab:audit_auroc}). These heuristics read only the realized progress curve: the best progress reached so far, the share of chunks that move backwards, and the largest drop from the running peak (Appendix~\ref{app:audit_comparison}).
The accumulated audit residual achieves $0.92$ trajectory-level AUROC and $0.85$ chunk-level AUROC, outperforming all baselines at both granularities.
The two learned reward models, RoboReward~\cite{roboreward} and Robometer~\cite{robometer}, reach $0.85$ and $0.87$ trajectory-level AUROC but each needs a separate VLM pass per frame, adding 65 to 70\,ms per chunk against 2\,ms for the audit (Appendix~\ref{app:audit_comparison}).
The advantage traces to how the commitment handles non-monotonic progress: monotonicity-based detectors flag legitimate recovery motions such as regrasping as failures, while the audit residual stays small whenever the policy \emph{expected} the temporary retreat and committed accordingly.
Figure~\ref{fig:audit_qualitative} illustrates this on a real-world cup-stacking rollout, where committed and realized curves track tightly, separate after an unexpected grasp slip, and re-align once the regrasp succeeds.
We scope this signal as a detection and interpretability tool rather than a closed-loop correction trigger. The diagnostic comes at zero additional cost, requiring no extra model and no weight update at inference. Learned reward models can score trajectories post hoc from any VLA, whereas the audit is available only to policies that commit to their own progress, in exchange for real-time monitoring calibrated to the policy's own progress scale (Appendix~\ref{app:audit_comparison}).

\vspace{-10pt}
\subsection{The Robustness of Progress Internalization}
\vspace{-6pt}
\label{sec:generalization}
\begin{wrapfigure}[13]{R}{0.45\textwidth}
  \centering
  \vspace{-0.22in}
  \includegraphics[width=\linewidth]{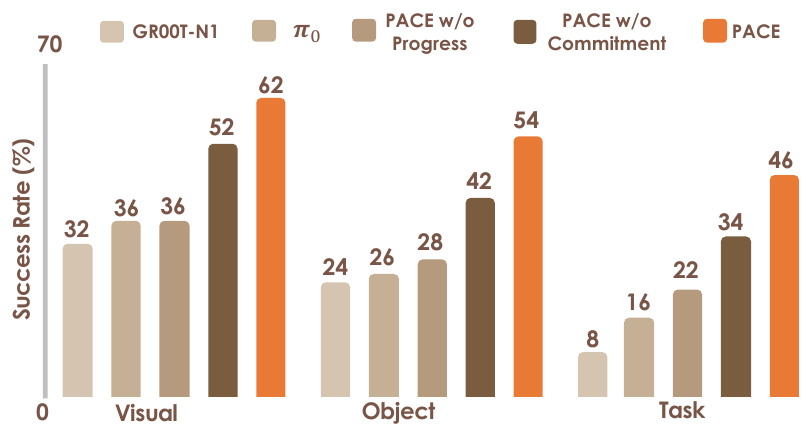
  }
  \vspace{-0.26in}
  \captionsetup{font=normalsize}
  \caption{\textbf{Real-world generalization comparisons.}
   The gap between \method{} and alternatives widens under perturbation with the benefit of progress internalization.}
  \label{fig:robustness}
  \vspace{-0.2in}
\end{wrapfigure}
We evaluate whether the progress interface generalizes beyond the training configuration by testing under three categories of distribution shift on the real-world platform (Figure~\ref{fig:robustness}): \emph{Visual} perturbation with randomized lighting and backgrounds, \emph{Object} perturbation with unseen instances not present in training, and \emph{Task} perturbation with new compositional instructions that alter goal structure.
PACE averages 54\% success across all three shift types, while $\pi_0$, GR00T~N1, and \emph{w/o~Progress} cluster between 21\% and 29\%.
The gap is most pronounced on Task perturbation, where PACE retains 46\% while GR00T~N1 drops to 8\%, suggesting that a calibrated awareness of explicit progress helps the policy coordinate across novel subtask sequences that it has never rehearsed. On Object perturbation PACE keeps 54\% against 42\% for \emph{w/o~Commitment} and at most 28\% for the other baselines.
Comparing PACE against \emph{w/o~Commitment} further reveals that the forward commitment grows more valuable out of distribution.
The two differ by 6.5\% in-distribution (Figure~\ref{fig:progress_ablation}) but by 11\% on average under shift, reaching 10\% on Visual perturbation alone.
This widening reflects a structural advantage of the full interface: when visual details change, a single absolute progress reading can become ambiguous, but the combination of foresight-anchored estimation, historical context, and forward commitment produces a richer temporal scaffold that remains interpretable even when surface-level observations drift from training. Each shift category is evaluated with 50 rollouts per method on both the single-arm and bimanual platforms (Appendix~\ref{app:real_env}).

\vspace{-10pt}
\subsection{Progress Source Compatibility}
\vspace{-6pt}
\label{sec:source_main}
\begin{wrapfigure}[12]{r}{0.44\textwidth}
  \vspace{-0.14in}
  \centering
  \captionsetup{font=normalsize}
  \captionof{table}{\textbf{Progress source compatibility.} Rank correlation and $p_\mathrm{cur}$ MAE on expert demonstrations, SR on LIBERO-Long.}
  \label{tab:source_main}
  \vspace{-0.06in}
  \scriptsize
  \begingroup
  \renewcommand{\arraystretch}{0.76}
  \setlength{\tabcolsep}{3pt}
  \arrayrulecolor{progWarmRule}
  \resizebox{0.96\linewidth}{!}{%
  \begin{tabular}{l c c c c}
  \toprule
  \textbf{Source} & \textbf{Labels} & \textbf{Rank} & \textbf{SR} & \textbf{MAE} \\
  \midrule
  Normalized time $t/T$          & no  & 0.72 & 92.0 & 0.121 \\
  CLIP geom.                     & no  & 0.78 & 92.4 & 0.089 \\
  Qwen3-VL hidden geom.          & no  & 0.82 & 92.8 & 0.074 \\
  Robometer~\cite{robometer}     & yes & 0.87 & 93.0 & 0.052 \\
  RoboReward~\cite{roboreward}   & yes & 0.88 & 93.4 & 0.048 \\
  \midrule
  DINOv2-S geom.                 & no  & 0.91 & 94.2 & 0.058 \\
  \rowcolor{progWarmHL}
  \textbf{DINOv2-B geom. (ours)} & no & \textbf{0.97} & \textbf{98.0} & \textbf{0.041} \\
  DINOv2-L geom.                 & no  & 0.93 & 95.2 & 0.050 \\
  DINOv2-G geom.                 & no  & 0.94 & 96.0 & 0.047 \\
  \bottomrule
  \end{tabular}}
  \arrayrulecolor{black}
  \endgroup
  \vspace{-0.3in}
\end{wrapfigure}
The default progress target comes from frozen DINOv2-B geometry, and we test whether the interface depends on this choice.
Table~\ref{tab:source_main} swaps the progress source while keeping the policy architecture, training data, and action decoder fixed.
Every source produces a working policy, with LIBERO-Long success between 92.0\% and 98.0\%.
Normalized time $t/T$, which treats every demonstration as uniformly paced, sets the lower end.
The two learned reward models tighten calibration (MAE 0.048 to 0.052) but reach only 93.0\% to 93.4\% success, while DINOv2-B geometry attains the highest rank correlation, the lowest MAE, and the highest success without dense labels or any additionally trained model.
Higher rank correlation generally coincides with higher success, so the quality of the source modulates the gain while the policy-side mechanism of predicting and conditioning on progress stays unchanged.
Within the DINOv2 family (lower block), all four encoder scales from ViT-S to ViT-g exceed 0.91 rank correlation and 94\% success, with ViT-B the strongest (Appendix~\ref{sec:app_source}).

\vspace{-10pt}
\section{Conclusion}
\label{sec:conclusion}
\vspace{-6pt}

Current VLA policies generate actions with no internal model of how
their own execution unfolds over time. \method{} addresses this
fundamental gap by internalizing task progress as a predictive
interface bridging perception and action. A \emph{foresight anchor}
predicted from observation and instruction grounds progress as a
geometric projection, and a compact past--present--future readout
conditions the action decoder so that progress actively shapes
execution rather than running alongside it. The same forward
commitment that drives action generation doubles as a built-in
consistency check at inference, detecting execution failures without
any external model.
Experiments across LIBERO, SimplerEnv, and real-world single-arm and
bimanual platforms demonstrate that \method{} effectively achieves
98.7\% on LIBERO and 74\% on real-world manipulation, with the
advantage most pronounced on long-horizon tasks where temporal
grounding is essential. The progress signals are well-calibrated, the
internalization advantage remains robust under distribution shift, and
the commit-realize progress gap provides reliable failure detection at
zero additional cost.
More broadly, the \emph{perceive--commit--condition--verify} loop
establishes a promising design principle for equipping VLA policies
with temporal self-awareness. By requiring the model to predict its
own advancement before acting and verify the outcome afterward,
\method{} moves VLA design beyond purely reactive control toward
policies that track their own advancement progress. The
commit-then-verify principle naturally extends to other temporal
quantities such as subgoal completion or contact timing, pointing
toward richer forms of self-monitoring in future robot policies. We
believe that progress internalization, equipping the policy with a
calibrated sense of its own execution \emph{pace}, is an intuitive yet
effective paradigm for enabling robust control over increasingly
complex long-horizon tasks.

\textbf{Limitations and future work.}
The foresight anchor predicts a single terminal state, so the progress axis requires distinct start and goal embeddings.
Tasks that return to their initial configuration, or whose goal changes during execution, call for intermediate anchors that reset the progress scale over each segment.
The default visual source is most informative when advancement produces visible state change, and tactile or force-based progress is a natural extension for contact-rich manipulation.
The commitment audit detects failures but does not yet trigger recovery, and conditioning a replanning module~\cite{yuan2026embodiedr15} on the audit residual would close this loop (Appendix~\ref{app:limitations}).

\begin{ack}
Fei Ni was supported by a Marie Sk{\l}odowska-Curie Actions Postdoctoral Fellowship. Jiankang Deng was supported by the NVIDIA Academic Grant. The authors acknowledge the computing resources provided by Isambard-AI, part of the National AI Research Resource (AIRR).
\end{ack}

\newpage

{\small
\bibliographystyle{plainnat}
\bibliography{progressvla_curated}
}

\newpage
\appendix

\definecolor{progWarmHL}{HTML}{F5EDE4}

\section{Method Details}
\label{app:method}

\subsection{Progress Target Construction}
\label{app:target_construction}

\paragraph{Geometric progress.}
Given a demonstration trajectory $\tau = (o_0, o_1, \ldots, o_T)$
with language instruction $\ell$,
we extract frame-level embeddings $z_t = f_\psi(o_t) \in \mathbb{R}^{d}$
from a frozen encoder $f_\psi$.
The progress of any intermediate frame $o_t$
relative to a start--goal pair $(o_s, o_g)$
is defined as (reproducing the main-paper definition)
\begin{equation}
  p(z_t;\, z_s, z_g) \;=\; \frac{\langle\, z_t - z_s,\; z_g - z_s \,\rangle}{\|z_g - z_s\|_2^{2}}\,,
  \quad z_i = f_\psi(o_i)\,,
  \label{eq:app_progress}
\end{equation}
yielding $p = 0$ at the start and $p = 1$ at the goal by construction.
Only the two endpoints are pinned: an intermediate frame that overshoots the goal
or retreats behind the start projects outside $[0,1]$, so the training target is
$p_t^{\mathrm{gt}} = \mathrm{clamp}\big(p(z_t;\, z_s, z_g),\, 0,\, 1\big)$.
The formula measures what fraction of the total start-to-goal displacement
in representation space has been covered,
reducing a high-dimensional similarity landscape
to a single scalar that tracks task advancement
regardless of trajectory duration or execution pace.
Increment targets follow directly:
$\Delta p_{\mathrm{prev}}^{\mathrm{gt}}(k) = p_k^{\mathrm{gt}} - p_{k-1}^{\mathrm{gt}}$
and
$\Delta p_{\mathrm{next}}^{\mathrm{gt}}(k) = p_{k+1}^{\mathrm{gt}} - p_k^{\mathrm{gt}}$,
where $k$ indexes chunk boundaries.

\paragraph{What the projection assumes.}
Eq.~\eqref{eq:app_progress} pins only the two endpoints, so it fixes the scale at $0$ and $1$ without constraining the path between them. Increments along the single axis add up, and any route that reaches the goal reads $1$ whatever order its stages follow.
On 19 rollouts of order-interchangeable two-object tasks, the two stage displacements sum to $0.944$ to $1.000$ of the axis whichever object is handled first.
The definition does not require monotonic advancement. On the 379 LIBERO-Long expert demonstrations, $39.9\%$ of frame-to-frame increments (stride 4) are negative, while the target still correlates with time (Spearman $\rho(t,p)=0.72$). Normalized time $t/T$ is the only strictly monotone source in Table~\ref{tab:app_source} and also the weakest ($92.0\%$ vs.\ $98.0\%$ LIBERO-Long success). \method{} does not rely on monotonicity, since realized increments enter the decoder signed and the forward commitment is a signed target.
The one working assumption is that the start--goal pair identifies the task, with $\|z_g - z_s\|$ bounded away from zero. On the same demonstrations, the task-mean axis length on unit-normalized DINOv2-B embeddings ranges from $0.610$ to $0.895$, and the smallest single-episode length is $0.510$. Tasks whose initial and terminal configurations coincide fall outside this assumption, as noted in the limitations (Section~\ref{sec:conclusion}). On Cup Stack-and-Restore, a diagnostic task built for this case in which three cups are stacked into a pyramid, dismantled and returned to their marked initial poses, every endpoint-conditioned source (our geometric read-out, LIV~\cite{liv}, RoboReward-8B~\cite{roboreward}) stays at 12 to 16\% success, the level of normalized time; ordered keyframes supplied by hand raise PACE to 34\%, and on LIBERO the same re-anchoring lifts per-task correlation by 0.25 to 0.48 for every visual source we tested.

\subsection{Pretraining Dataset}
\label{app:dataset}

Stage~1 requires only demonstration videos paired with language instructions,
with no action labels needed.
We curate \textbf{Progress-Mixture-260K},
a multi-embodiment pretraining mixture
totaling approximately 260K demonstration episodes
from a subset of Open X-Embodiment~\cite{open_x_embodiment_rt_x_2023},
DROID~\cite{droid},
and MolmoAct~\cite{molmoact},
spanning three robot platforms.
DROID contributes 55K episodes (21\%) on Franka
with dense 15~FPS coverage across 564 in-the-wild scenes.
Fractal~(RT-1)~\cite{rt1} supplies 90K episodes (35\%) on Google Robot at 3~FPS,
offering extensive task variations for compositional generalization.
Bridge~V2~\cite{bridgev2} provides 55K episodes (21\%) from WidowX at 5~FPS,
covering broad object and scene diversity.
BC-Z~\cite{bcz} contributes 45K episodes (17\%) on Google Robot at 10~FPS
with high-quality teleoperated pick-and-place demonstrations.
MolmoAct adds 15K episodes (6\%) of Franka household manipulation,
providing longer-horizon tasks that complement the shorter-horizon OXE data.
The resulting platform distribution is approximately
27\% Franka, 52\% Google Robot, and 21\% WidowX.

\section{Implementation Details}
\label{app:impl}

\subsection{Model Architecture}
\label{app:model_arch}

\method{} follows the widely adopted two-module VLA design
in which a pretrained vision-language model produces a contextual representation
that an action decoder converts into continuous motor commands~\cite{pi0,groot,univla}.
The VLM backbone is Qwen3-VL-4B~\cite{qwen3vl},
a 4-billion-parameter vision-language model
that fuses multi-resolution visual tokens with language embeddings
through interleaved attention.
The action decoder is a flow-matching DiT
that generates action chunks via 4-step denoising,
following the formulation demonstrated in $\pi_0$~\cite{pi0} and GR00T N1~\cite{groot}.

The progress interface appends $K{+}2$ learnable query tokens
to the backbone input sequence, initialized from the embedding layer.
$K$ tokens $\mathbf{q}_{\mathrm{goal}}$ are dedicated to foresight anchor prediction:
their layer-18 hidden states are mean-pooled
and projected through a two-layer MLP head to $\mathbb{R}^{d}$
(matching the visual encoder's CLS dimension, $d{=}768$ for the default DINOv2-Base).
The remaining two tokens $q_p$ and $q_{\Delta p}$ each project
to a single progress value through a dedicated linear head,
producing the absolute progress reading and forward commitment respectively. The realized increment $\Delta p_{\mathrm{prev}}$ enters the backbone as a scalar input token, so it shapes the states from which $p_{\mathrm{cur}}$ and $\Delta p_{\mathrm{cur}}$ are read out and, through them, the action decoder.

Progress conditioning tokens are prepended to the DiT input sequence
rather than injected via AdaLN,
following our ablation in Section~\ref{app:interface_ablations}
showing that token prepend yields 0.9\% higher success on LIBERO.
The conditioning MLPs (2-layer, hidden dimension 768)
are zero-initialized so that early Stage~2 training
receives no progress signal,
allowing the DiT to first converge under its standard flow-matching objective
before gradually incorporating progress information.
The commitment audit operates at inference time
as a sliding-window residual over $W{=}3$ chunks
with threshold $\tau{=}0.04$ (Section~\ref{app:inference}).

\subsection{Training and Hyperparameters}
\label{app:hyperparams}

\begin{table}[t]
\centering
\caption{Training hyperparameters.
Stage~1 pretrains progress perception on Progress-Mixture-260K without action labels.
Stage~2 finetunes the full model for action generation on downstream task demonstrations.}
\label{tab:app_hparams}
\vspace{0.05in}
\scriptsize
\renewcommand{\arraystretch}{0.98}
\setlength{\tabcolsep}{4pt}
\begin{tabular}{lcc}
\toprule
\textbf{Hyperparameter} & \textbf{Stage 1: Progress Pretrain} & \textbf{Stage 2: Action Finetuning} \\
\midrule
Data & Progress-Mixture-260K ($\sim$260K episodes) & Task-specific demos \\
Backbone & Qwen3-VL-4B (frozen) & Qwen3-VL-4B (full; LoRA for real) \\
Trainable parameters & Query tokens $+$ projection heads & All (sim) / DiT $+$ LoRA $+$ heads (real) \\
Action decoder & --- & Flow-matching DiT \\
LoRA rank & --- & --- (sim) / 16 (real) \\
LoRA target modules & --- & --- (sim) / $q, v$ projections (real) \\
Optimizer & AdamW & AdamW \\
Learning rate & $1 \times 10^{-4}$ & $4{\times}10^{-5}$ / $1{\times}10^{-5}$ / $1{\times}10^{-4}$ (base / VLM / DiT) \\
LR schedule & Cosine decay & Cosine decay \\
Warmup steps & 500 & 5000 \\
Per-GPU batch size & 16 & 16 \\
Gradient accumulation & 2 & 1 \\
Number of GPUs & 8$\times$ H200 & 4$\times$ GH200 \\
Effective batch size & $16 \times 2 \times 8 = 256$ & $16 \times 1 \times 4 = 64$ (sim) / 128 (real) \\
Training steps & 30K & 30K (LIBERO) / 80K (Bridge) / 20K (real) \\
$\lambda_p$ (progress) & 0.5 & --- \\
$\lambda_c$ (consistency) & 0.1 & --- \\
$\lambda_\Delta$ (commitment) & --- & 0.1 \\
$\lambda_{\mathrm{aux}}$ (auxiliary pretrain) & --- & 0.1 \\
Denoising steps (DiT) & --- & 4 \\
Action chunk size $H$ & --- & 8 (LIBERO) / 16 (Bridge) / 10 (real) \\
Training time & $\sim$25h & $\sim$7h (sim) / $\sim$4h (real) \\
\bottomrule
\end{tabular}
\end{table}

Table~\ref{tab:app_hparams} lists all hyperparameters for both stages.

\subsection{Inference Protocol}
\label{app:inference}

\paragraph{Commitment audit.}
After each chunk executes,
we compare the realized increment $\Delta p_{\mathrm{actual}}(k)$
against the forward commitment $\Delta p_{\mathrm{cur}}^{\mathrm{commit}}(k)$
that was produced \emph{before} execution.
The absolute residual $|\Delta p_{\mathrm{audit}}(k)|$
is accumulated over a sliding window of $W{=}3$ chunks;
when the windowed mean exceeds a threshold $\tau{=}0.04$,
the system flags a potential execution failure.
We fix $W{=}3$ and $\tau{=}0.04$ across all experiments
(LIBERO, SimplerEnv, and real-world platforms)
without per-task tuning.
In the current implementation
the audit signal is used purely for execution monitoring and offline diagnostics
rather than as a closed-loop correction trigger,
consistent with the scope discussed in Section~4.5 of the main paper.
Detection performance is evaluated
via trajectory-level and chunk-level AUROC
on human-annotated rollouts (Table~\ref{tab:app_audit_comparison}).

\section{Experiment Settings}
\label{app:exp_settings}

\subsection{Simulation Environments}
\label{app:sim_env}

We evaluate on two complementary simulation benchmarks that probe different aspects of progress-aware control: LIBERO for language-conditioned task diversity across multiple progress regimes, and SimplerEnv for cross-domain robustness under visual appearance shifts.

\paragraph{LIBERO.}
We assess manipulation capabilities across four task suites
on the Franka Panda arm~\cite{libero}:
\emph{Spatial} (spatial reasoning with position references),
\emph{Object} (object attribute variations),
\emph{Goal} (goal specification diversity),
and \emph{Long} (compositional long-horizon tasks
requiring multiple sequential subtask completions).
We finetune \textbf{a single checkpoint jointly across all four suites}
for 30K steps with effective batch size 64 and action chunk size $H{=}8$.
Each suite contains 10 tasks,
and we evaluate over 50 rollouts per task with randomized initial states.
Success is determined by task-specific programmatic checks,
including object placement within tolerance thresholds
and sequential subtask completion for Long.
LIBERO-Long is the primary stress test for our method:
its 10 tasks each require 3--5 sequential subtasks
where errors at any boundary can cascade,
making temporal grounding essential.
We report all four suites rather than Long alone,
since a useful progress interface should preserve short- and medium-horizon competence
without introducing unnecessary overhead.

\paragraph{SimplerEnv.}
We evaluate cross-domain transfer on the WidowX manipulation suite in SimplerEnv~\cite{simplerenv}, which tests robustness to visual appearance shifts through controlled lighting and background perturbations.
We train on Bridge dataset demonstrations and evaluate across four tasks: Put Spoon, Put Carrot, Stack Block, and Put Eggplant.
Each task is assessed over 24 episodes with systematic visual variations.
Training on real Bridge data and evaluating in simulation, on a platform whose morphology and camera viewpoint differ from the Franka setup of LIBERO, stress-tests whether the progress interface transfers across embodiments and visual domains.
We finetune for 80K steps with batch size 64 and action chunk size $H{=}16$.

\subsection{Real-World Environment}
\label{app:real_env}

\begin{wrapfigure}[18]{r}{0.5\textwidth}
    \centering
    \vspace{-0.30in}
    \includegraphics[width=0.94\linewidth]{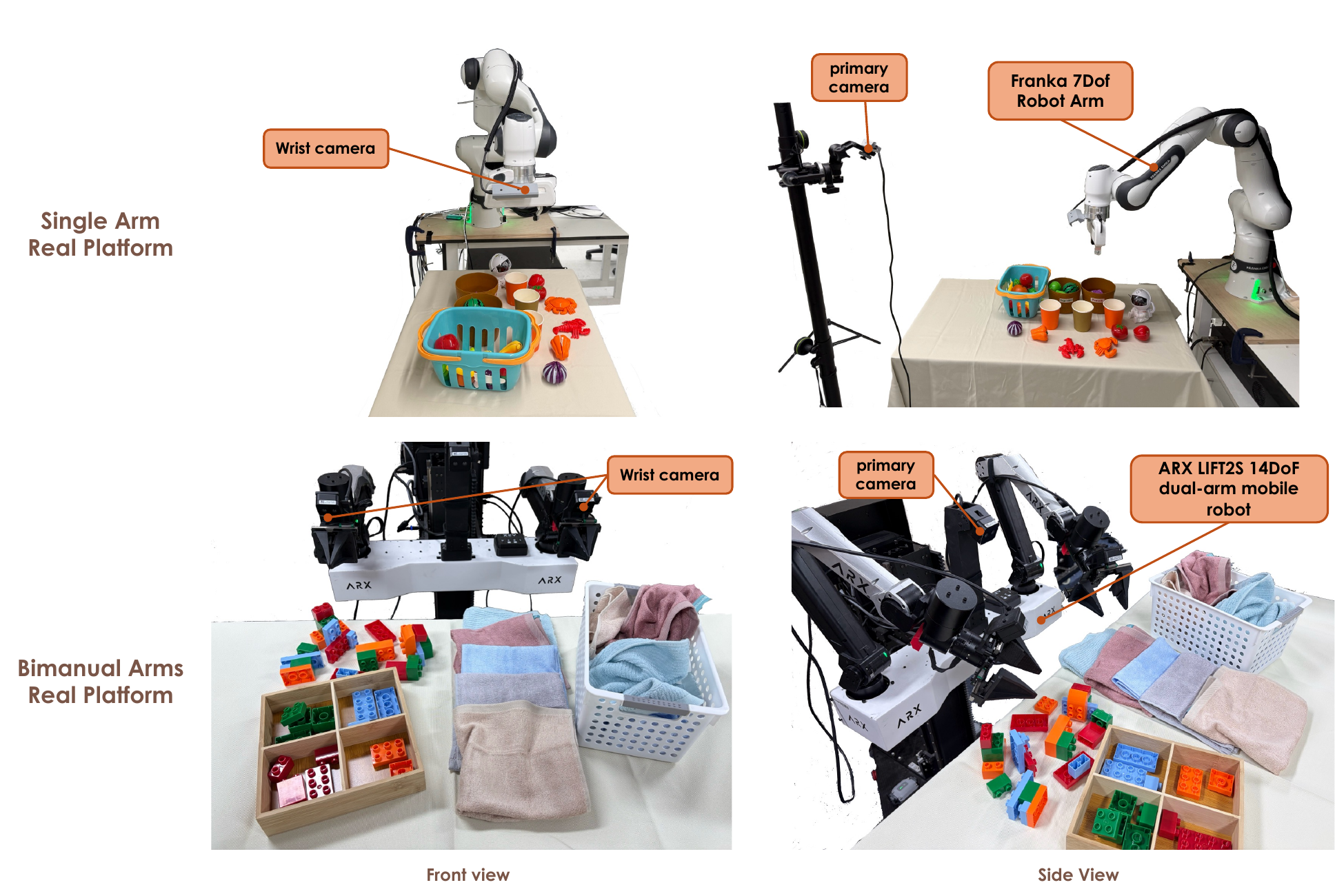}
\caption{\textbf{Real-world robot platforms.}
\emph{Top:} Single-arm Franka Research 3 (7-DOF) with wrist and exterior cameras
for Table Sorting and Cup Stacking.
\emph{Bottom:} Bimanual ARX Lift2S (14-DOF) with front-view and wrist cameras
for Towel Folding and Block Disassembly.
Both platforms run inference on a single RTX 5090 GPU for real-time control.}
    \label{fig:app_real_setup}
    \vspace{-0.2in}
\end{wrapfigure}
We deploy \method{} on two physical platforms
covering four tasks that each stress a different aspect of progress-aware control
(Figure~\ref{fig:app_real_setup}).

\paragraph{Generalization evaluation.}
To assess whether the progress interface transfers beyond the training configuration,
we evaluate under three categories of distribution shift
on the real-world platform.
\emph{Visual shift} alters the scene appearance
through randomized lighting, background replacement, and visual distractors
while keeping objects and instructions unchanged.
\emph{Object shift} replaces training objects with unseen instances
of similar semantic category
(e.g., different cup colors or food items not seen during demonstration collection).
\emph{Task shift} introduces novel compositional instructions
that alter the goal structure,
requiring the policy to coordinate across subtask sequences it has never rehearsed.
For each shift category,
we run 50 rollouts per method on the single-arm and bimanual platforms
and report success rate in Section~4.6.

\paragraph{Training protocol.}
For each real-world task, we collect 60 teleoperated demonstrations via kinesthetic teaching by two operators, recorded at 10\,Hz.
We finetune the Stage-2 model for 20K steps with batch size 128, action chunk size $H{=}10$, and LoRA rank 16.
Data augmentation includes random cropping ($\pm$10\%) and color jittering to improve robustness to lighting variations.
We set a maximum episode length of 300 timesteps (30 seconds at 10\,Hz), marking trials as failures if tasks remain incomplete.
All evaluation uses 50 rollouts per method with randomized object positions and scene layouts, and success is verified manually. All baselines are finetuned with identical demonstrations, training steps, batch size, and augmentation pipeline, differing only in their respective model architectures and progress interfaces. Baselines without progress interfaces (OpenVLA, SpatialVLA, UniVLA) use the same LoRA configuration and learning rate schedule.

\section{Additional Results and Analysis}
\label{app:results}

\subsection{Progress Interface Ablations}
\label{app:interface_ablations}

The main paper ablates three high-level components of the progress interface (Section~4.3).
Here we provide finer-grained variants
that isolate additional design questions
not addressed in the main paper,
including whether the foresight anchor alone suffices as a conditioning signal,
whether Stage~1 pretraining on Progress-Mixture-260K contributes beyond the architecture,
and how historical pace and forward commitment each shape action generation.
All variants share the same Qwen3-VL-4B backbone and action decoder;
only the progress pathway and training procedure differ. Table~\ref{tab:app_ablation} reveals a clear progression
from no progress awareness to the full interface.

\begin{table}[t]
\centering
\caption{Fine-grained progress interface ablations.
LIBERO: average success rate across all four suites (\%).
Real: average over four real-world tasks (\%).
Upper block varies \emph{what} enters the action decoder;
middle block varies \emph{training procedure};
lower block varies \emph{how} progress enters the decoder.
Bold marks the full model.}
\label{tab:app_ablation}
\vspace{0.05in}
\scriptsize
\renewcommand{\arraystretch}{0.92}
\setlength{\tabcolsep}{5pt}
\begin{tabular}{lcc}
\toprule
\textbf{Variant} & \textbf{LIBERO Avg (\%)}~$\uparrow$ & \textbf{Real Avg (\%)}~$\uparrow$ \\
\midrule
Base VLA (no progress) & 94.0 & 45.0 \\
Foresight anchor only (backbone shaping, no DiT input) & 95.2 & 48.0 \\
Foresight conditioned ($\hat{z}_g$ $\to$ DiT, no progress scalars) & 96.0 & 56.0 \\
Co-decode (progress heads active, not fed back to the decoder) & 95.4 & 56.5 \\
Condition on $p_{\mathrm{cur}}$ only & 97.2 & 64.0 \\
w/o Commitment ($p_{\mathrm{cur}} + \Delta p_{\mathrm{prev}}$, no $\Delta p_{\mathrm{cur}}$) & 97.6 & 67.5 \\
w/o History ($p_{\mathrm{cur}} + \Delta p_{\mathrm{cur}}$, no $\Delta p_{\mathrm{prev}}$) & 97.4 & 66.0 \\
\midrule
w/o Stage~1 pretrain (all heads trained from scratch in Stage~2) & 96.4 & 58.5 \\
\midrule
AdaLN conditioning & 97.8 & 69.0 \\
\rowcolor{progWarmHL}
\textbf{\method{} (token prepend)} & \textbf{98.7} & \textbf{74.0} \\
\bottomrule
\end{tabular}
\vspace{-16pt}
\end{table}

\subsection{Failure Detection Comparison}
\label{app:audit_comparison}

Section~4.5 shows that the commitment audit
outperforms heuristic baselines for execution failure detection.
To place this result in broader context,
we extend the comparison to include
RoboReward~\cite{roboreward} and Robometer~\cite{robometer},
two recent general-purpose reward models
that represent the current state of learned trajectory evaluation.
For each detector, we run inference on the same set of human-annotated rollouts
from LIBERO and real-world tasks.
External reward models score every frame
and accumulate per-chunk score deltas over the same sliding window ($W{=}3$)
used by the commitment audit,
ensuring that all methods operate on identical temporal granularity.

\paragraph{Heuristic baselines.}
Writing $p_k$ for the progress at chunk $k$, the three heuristic detectors score a rollout from the realized progress curve alone. \emph{Low $p_\mathrm{cur}$} measures how far the best progress reached so far falls short of completion, $s = 1 - \max_{j \le k} p_j$. \emph{Negative realized $\Delta p$} is the fraction of chunks that move backwards, $s = \frac{1}{k}\sum_{j \le k} \mathbf{1}[\Delta p_j < 0]$. \emph{Monotonicity violation} is the largest drawdown from the running peak, $s = \max_{j \le k}\big(\max_{i \le j} p_i - p_j\big)$. The commitment audit instead averages the residual of Eq.~\eqref{eq:audit} over the last $W{=}3$ chunks, $s = \frac{1}{W}\sum_{j=k-W+1}^{k} |\Delta p_{\mathrm{audit}}(j)|$. Because the heuristics see only what was realized, an intended regrasp and a failure look the same to them, whereas the audit compares each realized increment with the policy's own earlier commitment.

\begin{table}[t]
\centering
\caption{Failure detection comparison on human-annotated rollouts from LIBERO and real-world tasks.
The commitment audit achieves the strongest detection accuracy
as a built-in byproduct of the progress interface,
without requiring any additional model or inference overhead.}
\label{tab:app_audit_comparison}
\vspace{0.05in}
\scriptsize
\renewcommand{\arraystretch}{0.98}
\setlength{\tabcolsep}{4.5pt}
\begin{tabular}{llccc}
\toprule
\textbf{Detector} & \textbf{Type} & \textbf{Extra latency} & \textbf{Traj.\ AUROC}~$\uparrow$ & \textbf{Chunk AUROC}~$\uparrow$ \\
\midrule
Low $p_{\mathrm{cur}}$ & heuristic & --- & 0.72 & 0.65 \\
Neg.\ realized $\Delta p$ & heuristic & --- & 0.78 & 0.71 \\
Monotonicity violation & heuristic & --- & 0.80 & 0.74 \\
\midrule
RoboReward~\cite{roboreward} & learned reward & +65\,ms & 0.85 & 0.78 \\
Robometer~\cite{robometer} & learned reward & +70\,ms & 0.87 & 0.81 \\
\midrule
\rowcolor{progWarmHL}
\textbf{Commitment audit (ours)} & \textbf{built-in} & \textbf{+2\,ms} & \textbf{0.92} & \textbf{0.85} \\
\bottomrule
\end{tabular}
\vspace{-16pt}
\end{table}

\textbf{The commitment audit matches dedicated reward models at negligible cost.}
Table~\ref{tab:app_audit_comparison} reports trajectory-level and chunk-level AUROC
across all six detectors.
The two learned reward models substantially outperform the heuristic baselines,
reaching 0.85--0.87 trajectory AUROC,
reflecting the strong semantic grounding
that large-scale trajectory supervision provides.
The commitment audit achieves 0.92 trajectory AUROC and 0.85 chunk AUROC,
the highest on both metrics,
while adding only 2\,ms of latency
since the residual between committed and realized increments
is already computed as part of the standard inference loop.
Each learned reward model, by contrast,
requires a separate VLM forward pass per frame,
adding 65--70\,ms per chunk.

\subsection{Progress Source Compatibility}
\label{sec:app_source}

The experiments above use DINOv2-Base geometry as the default progress source.
This section examines how the interface behaves
when the underlying source changes,
first across \emph{encoder scales} within the DINOv2 family
and then across entirely different \emph{source families},
while keeping the policy architecture, training data, and action decoder identical in every case.
All calibration metrics (rank correlation, $p_{\mathrm{cur}}$ MAE)
are computed against geometric ground truth
on curated expert demonstrations spanning LIBERO and OXE
(covering Franka, WidowX, and DROID platforms),
which exhibit near-monotonic forward advancement
and thus provide a stable reference for assessing signal quality.
Success rate is reported on LIBERO-Long.

\begin{table}[t]
\centering
\caption{Progress source compatibility.
Upper block: cross-family comparison (ordered by rank correlation).
Lower block: DINOv2 encoder-scale comparison (ordered by model size).
Calibration metrics are evaluated on curated expert demonstrations
spanning LIBERO and OXE; SR is reported on LIBERO-Long.
All variants share identical policy architecture, training data, and action decoder.}
\label{tab:app_source}
\vspace{0.05in}
\scriptsize
\renewcommand{\arraystretch}{0.92}
\setlength{\tabcolsep}{5.5pt}
\begin{tabular}{lccccc}
\toprule
\textbf{Progress source} & \textbf{Labels} & \textbf{Extra model} & \textbf{Rank corr.}~$\uparrow$ & \textbf{SR (\%)}~$\uparrow$ & $p_{\mathrm{cur}}$ \textbf{MAE}~$\downarrow$ \\
\midrule
Normalized time $t/T$         & no  & no       & 0.72 & 92.0 & 0.121 \\
CLIP endpoint geom.           & no  & frozen   & 0.78 & 92.4 & 0.089 \\
Qwen3-VL hidden geom.         & no  & backbone & 0.82 & 92.8 & 0.074 \\
Robometer                     & yes & trained  & 0.87 & 93.0 & 0.052 \\
RoboReward                    & yes & trained  & 0.88 & 93.4 & 0.048 \\
\midrule
DINOv2-S geom.\ (ViT-S/14)    & no  & frozen   & 0.91 & 94.2 & 0.058 \\
\rowcolor{progWarmHL}
\textbf{DINOv2-B geom.\ (default)} & \textbf{no} & \textbf{frozen} & \textbf{0.97} & \textbf{98.0} & \textbf{0.041} \\
DINOv2-L geom.\ (ViT-L/14)    & no  & frozen   & 0.93 & 95.2 & 0.050 \\
DINOv2-G geom.\ (ViT-g/14)    & no  & frozen   & 0.94 & 96.0 & 0.047 \\
\bottomrule
\end{tabular}
\vspace{-20pt}
\end{table}

\textbf{All DINOv2 scales exhibit progress geometry, with ViT-B as the practical sweet spot.}
The lower block of Table~\ref{tab:app_source} evaluates four DINOv2 variants
spanning a 40$\times$ parameter range (ViT-S/14 through ViT-g/14).
All four achieve rank correlation above 0.91 and SR above 94\%,
indicating that the start-to-goal projection captures
a property broadly shared across the DINOv2 representation family.
ViT-B/14 achieves the strongest overall calibration
(rank correlation 0.97, SR 98.0\%)
and stands notably above the other three scales,
which cluster between 94\% and 96\% SR.
One plausible explanation is that the foresight anchor must be \emph{predicted}
from the VLM hidden state,
and a moderate target dimension ($d{=}768$ for ViT-B)
may offer a favorable balance between learnability of this prediction
and the expressiveness needed to distinguish progress-relevant variation.
ViT-S compresses the target to $d{=}384$,
possibly limiting fine-grained discrimination,
while ViT-L ($d{=}1024$) and ViT-g ($d{=}1536$) expand it
without yielding commensurate gains in the downstream conditioning loop.
We adopt ViT-B/14 as the default,
noting that the other variants remain viable
and may close the gap with additional pretraining data or longer Stage~1 schedules.

\section{Limitations and Future Work}
\label{app:limitations}

Building and evaluating the progress interface across simulation and real-world platforms has revealed both the reach and the natural boundaries of the current design. The observations below outline where these boundaries point to concrete extensions, each building directly on the progress interface that PACE establishes.

\textbf{Hierarchical anchoring for compositional tasks.}
The foresight anchor predicts a single terminal-state embedding, which provides a stable and effective reference for manipulation tasks with a well-defined endpoint. Compositional tasks with conditional branching or goals that shift mid-execution could benefit from a richer representation, and the commit-then-verify loop is not inherently tied to a single anchor. A natural extension is a hierarchy of intermediate anchors, each grounding progress over a local task segment with its own commitment and audit axis. Subtask-level commitments would guide immediate actions while a global commitment tracks coarse advancement across segments, enabling the policy to reset its local progress scale after each boundary. Discovering these intermediate anchors automatically from unlabeled demonstrations, for instance through keyframe identification~\cite{kou2024kisa} or changepoint detection in the foresight embedding trajectory, is a tractable problem that could unlock substantially longer task compositions than the current interface supports. Future frames forecast by a streaming video model~\cite{lu2026raven} are another possible source of such anchors. Visual planners that generate subgoal images~\cite{susie,ni2024generate} and stage-based reward models such as R$^2$VLM~\cite{r2vlm} and VICtoR~\cite{victor} are natural sources as well.

\textbf{From detection to active recovery.}
The commitment audit surfaces execution failures within a few chunks at zero additional cost, providing a temporally localized, signed error signal that is well suited to drive a recovery module. A promising direction is to condition a lightweight replanning policy on the audit residual, using its magnitude and sign to select among strategies such as reattempting the current subtask, retreating to a previous stable configuration, or requesting human assistance. The residual could also modulate action-generation temperature, encouraging more exploratory behavior when coherence breaks down and more conservative execution when the gap is small. Combining this with the hierarchical anchoring above, where the policy can re-enter any subtask boundary after a detected deviation, would close the loop between detection and correction. Choosing among $K{=}4$ sampled chunks with a lightweight head that predicts each one's commit-realize deviation already improves LIBERO-Long by 0.8\%.

\end{document}